\pdfoutput=1
\documentclass[pdflatex,sn-nature]{sn-jnl}

\usepackage{graphicx}%
\usepackage{multirow}%
\usepackage{amsmath,amssymb,amsfonts}%
\usepackage{mathrsfs}%
\usepackage{xcolor}%
\usepackage{textcomp}%
\usepackage{manyfoot}%
\usepackage{booktabs}%

\unnumbered% Nature Communications uses unnumbered section headings

\begin{document}

\title[Executable contracts and version selection in AI agents]{Executable contracts and version selection govern capability retention in artificial intelligence agents}

\author[1,2]{\fnm{Tianyi} \sur{Yu}}\email{tianyiyu@zju.edu.cn}

\author*[1,2,3]{\fnm{Lilin} \sur{Wang}}\email{lilin.wang@zju.edu.cn}

\affil[1]{\orgdiv{State Key Laboratory of Ocean Sensing \& Ocean College}, \orgname{Zhejiang University}, \orgaddress{\city{Zhoushan}, \postcode{316021}, \country{China}}}

\affil[2]{\orgdiv{Institute of Fundamental and Transdisciplinary Research}, \orgname{Zhejiang University}, \orgaddress{\city{Hangzhou}, \postcode{310058}, \country{China}}}

\affil[3]{\orgdiv{Ocean Research Institute}, \orgname{Zhejiang University}, \orgaddress{\city{Zhoushan}, \postcode{316021}, \country{China}}}

\abstract{Artificial intelligence agents handing over scientific control software across isolated sessions can archive every revision yet still lose verified physical capability. Built atop OmniForge, we formalize TENET, an executable-contract framework that binds each transferable program to a typed six-tuple record, decouples computational identity from qualification authority via orthogonal cryptographic hashes, and enforces deployment selection and rollback gating. Across 1,753 frozen programs and 1,358,528 simulated robot-arm replays, catalogue filtering alone left only 1 of 1,824 targets uninterrupted across five generations despite 246 passes at both endpoints. Uniform eight-target validation selection on frozen archives narrowed TENET's extended-model lead over a tool graph from 33.07 to 4.69 percentage points, while per-handover continuity gating cut mid-lineage losses from 419 to 7 across 3,770 endpoint-passing tasks. Orthogonalizing operating cues reversed dispatch gains, and three additional engineering workloads verify provenance invalidation and applicability refusal while demarcating formal governance from physical modelling competence.}


\maketitle

\section{Introduction}\label{sec:introduction}

When a laboratory hands over a robotic arm, a departing team may archive every revision of its control software alongside records of a successful reach. Months later, a successor opens the files and the arm moves smoothly, yet it can no longer settle on the target. The payload may have shifted, the acceptance tolerance may have tightened, sensor conventions may have changed, or the successor may have invoked a different revision; the final trial alone cannot tell these causes apart.

Human cumulative culture overcomes individual turnover through a cultural ratchet: useful innovations outlive their originators and serve as reliable substrates for later refinement\cite{culture,design}. That ratchet relies not merely on verbal instruction, but on external, executable specifications such as engineering blueprints, mathematical notation and reproducible protocols. Contemporary artificial intelligence (AI) agents already learn by imitation, distil reusable program libraries and retrieve executable skills\cite{imitation,dream,voyager,skill}, while scientific agents wire tools into dependency graphs and package interactive analytical pipelines\cite{scitool,paper}. Yet whenever a coding agent closes an isolated session, any dimensional convention, coordinate frame or acceptance margin left outside a machine-checkable contract vanishes across a digital River Lethe. Repositories accumulate bare scripts and lossy notes without guaranteeing that verified physical capability accumulates with them.

Resolving this impasse requires defining how transferable procedural knowledge should be represented and governed. Here we formalize and systematically dissect TENET (Towards Evolving Networks of Executable Thought) atop OmniForge, a deterministic execution and provenance runtime for reproducible scientific computation. Across this study, TENET is not merely another memory baseline competing on a leaderboard, but serves two explicit roles. Architecturally, it provides an executable contract language, an orthogonal dual-hash provenance calculus and a verification-gated handover protocol specifying how successors safely compose prior procedures, when stored conclusions must be invalidated and how deployment gates stop regressive revisions from overwriting working code. Methodologically, TENET and OmniForge preserve immutable deployed snapshots and independent replay traces, allowing us to freeze every submitted program after the authors depart and isolate the distinct effects of catalogue filtering, deployment selection, per-handover continuity and context routing.

Below we first lay out TENET's formal contract schema, orthogonal dual-hash replay equivalence and four operational pillars step by step. We then examine which governance layer drives retention across five-generation robot-arm handovers through a 32-configuration factorial dissection of lineage L075, a comparison of catalogue-only TENET in 14B against deployment-gated TENET in 80B, counterfactual validation selection and continuity gating on frozen archives, and orthogonal factor crossing. Finally, we stress-test TENET's remaining pillars across a 20 MW floating wind turbine, a dual-source rotary stage and transient electrothermal control. Because the preceding dual-source rotary test in the original sequential design did not meet its statistical threshold for confirmatory testing, all analyses of robot-arm handover mechanisms below are reported strictly as exploratory studies.

\section{Results}\label{sec:results}

\subsection{TENET executable contracts and dual-identity provenance}

Bare source code breaks silently across handovers because it leaves two essential classes of contract outside the executable artifact. The first is state-aware interface and applicability composition. A single elbow-angle port can report either the absolute orientation of the forearm or its angle relative to the upper arm; even when both use radians, converting the first to the second is impossible without a simultaneous shoulder-angle reading. Consider a simple two-stage pipeline: if an upstream procedure converts 20 \ensuremath{^\circ}C into 293.15 K for a downstream device admitting 290--300 K, inspecting the raw input 20 falsely rejects a valid call, whereas if an upstream step heats 295 K to 305 K, inspecting only the initial state falsely admits an out-of-range execution. Composing an upstream operator $F_i$ with a downstream stage $F_j$ through a semantic adapter $M_{ij}$ therefore requires verifying the transformed intermediate state against the downstream admissible domain $A_j$:

\begin{equation}\label{eq:1}
x\in A_i,\qquad M_{ij}(F_i(x))\in A_j
\end{equation}

with both maps well defined on the indicated arguments. On a controlled 100-input finite composition benchmark, intersecting declared static domains admitted 30 invalid compositions, omitting the intermediate map yielded 9 false admissions and 3 false refusals, and checking the post-map state in equation~(\ref{eq:1}) drove both error classes to zero (Supplementary Note 1).

Drawing on formal software contracts and build-system dependency tracking\cite{classic,contracts,build}, TENET encodes each transferable method as a typed six-tuple record (Fig. 1a):

\begin{equation}\label{eq:2}
\mathcal{S}=(\mathcal{D},P,A,V,G,O)
\end{equation}

Here interface dictionary $\mathcal{D}$ binds every port to a physical quantity, unit, reference frame and observation convention, program lock $P$ fixes code and execution environment, applicability domain $A$ declares evidence-supported preconditions, verifier $V$ registers independent acceptance checks, dependency graph $G$ tracks upstream links, and accountability record $O$ assigns authorship and auditing ownership. Independence of verifier $V$ is essential: in a coordinate-mirroring fault test, an evaluator sharing the defect admitted all 8 faulty candidates and caused all 32 downstream tasks to fail, whereas an independent reference evaluator rejected all 8 faulty candidates while admitting all 8 valid ones (Supplementary Note 1).

TENET's second foundational mechanism is orthogonal separation of computational identity from qualification authority. In scientific computation, a node's numerical output $y_i$ and its authorization verdict $d_i$ under current specifications obey different invalidation rules. Given a canonical encoding and cryptographic digest $H$, the execution engine assigns each node $i$ two distinct identities (Fig. 1a):

\begin{equation}\label{eq:3}
a_i=H(P_i,x_i,\{(a_k,y_k)\}_{k\in G_i^c})
\end{equation}

\begin{equation}\label{eq:4}
q_i=H(a_i,y_i,r_i,e_i,V_i,\{(q_k,d_k)\}_{k\in G_i^q})
\end{equation}

Computation hash $a_i$ hashes only the locked program and environment $P_i$, canonical external inputs $x_i$ and numerical ancestors $\{(a_k,y_k)\}_{k\in G_i^c}$; any solver parameter that alters numerical trajectories belongs inside $a_i$ even if informally called a tolerance. Qualification hash $q_i$ layers acceptance rule $r_i$, supporting evidence $e_i$, independent verifier $V_i$ and qualification ancestors $\{(q_k,d_k)\}_{k\in G_i^q}$ atop $a_i$ and $y_i$. This orthogonal split establishes a deterministic replay equivalence principle: on a finite directed acyclic graph of deterministic operators with complete canonical inputs and collision-free digests, incremental execution that reuses cached outputs solely when hashes match reproduces bit-identical numerical values and verdicts to full recomputation, while revoking stale downstream approvals precisely along qualification edges whenever $r_i$ tightens (Supplementary Note 1).

Across multi-generation workflows, these formal constructs translate into four operational pillars examined in turn below. The first contrasts passive catalogue filtering against enforced deployment gating and rollback. The second applies budgeted validation selection and per-handover continuity constraints to recover dormant skills and prevent mid-lineage dark ages. The third audits context-dependent dispatch under orthogonalized operating cues, while the fourth stress-tests orthogonal dual-hashing, semantic interface preflight and applicability-domain refusal across floating-turbine, rotary and electrothermal workloads (Fig. 1e). Individual workloads implement specific subsets of equations~(\ref{eq:1})--(\ref{eq:4}).

\subsection{Retention decomposition and dissection of lineage L075}

A static record schema alone cannot reveal where capability disappears across handovers. For each handover architecture within a lineage, let $Y_{gj} \in \{0,1\}$ indicate whether the program delivered at generation $g$ passes fixed target $j$, scoring missing submissions as failures. Across a five-generation archive (G0 to G4), TENET's evaluation framework measures three distinct quantities: historical union coverage $U$ (targets passed at least once), retrospective best single version $B$, and deployed final score $D$ (Fig. 1b,c):

\begin{equation}\label{eq:5}
U=\sum_{j=1}^{24}\max_{0\leq g\leq4}Y_{gj},\quad B=\max_{0\leq g\leq4}\sum_{j=1}^{24}Y_{gj},\quad D=\sum_{j=1}^{24}Y_{4j}
\end{equation}

\begin{equation}\label{eq:6}
U-D=(U-B)+(B-D)
\end{equation}

Equation~(\ref{eq:6}) decomposes cross-generation loss into two terms: $B-D$ quantifies the net gain recoverable in hindsight through one change of version, whereas $U-B$ marks the irreducible coverage gap imposed by restricting deployment to a single controller across all targets. Both maxima are computed within each archive before summing across lineages as retrospective upper bounds; $B-D$ does not guarantee that a pre-test selector will find the winner, nor does $U-B$ guarantee that a feasible per-target dispatcher exists. This coordinate frame aligns candidate code synthesis\cite{llm,alpha,codet}, algorithm selection and robotic adaptation\cite{rice,aslib,robot}, and continual-learning regression\cite{forget,walk} on the exact same fixed target bank (Fig. 1d).

\begin{figure}[!htbp]
\centering
\includegraphics[width=\textwidth,height=0.68\textheight,keepaspectratio]{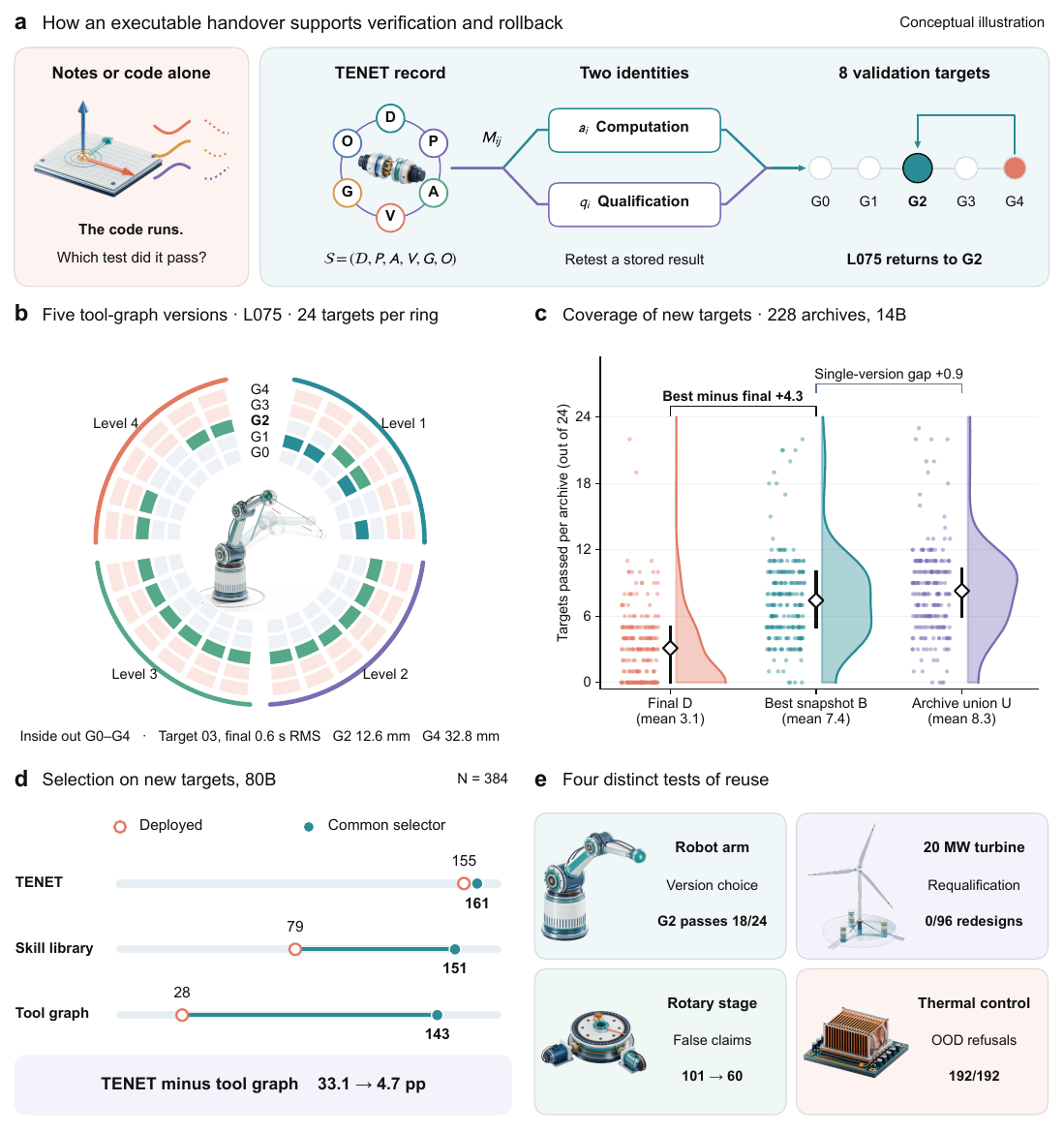}
\caption{\textbf{TENET executable-contract architecture, retention decomposition and four validation workloads.} \textbf{a}, Left, bare-code or prose handover lacking verifiable acceptance criteria; right, TENET six-tuple record $\mathcal{S}=(\mathcal{D},P,A,V,G,O)$, semantic adapter $M_{ij}$, orthogonal compute ($a_i$) and qualification ($q_i$) hashes, and the eight-target rollback on lineage L075 (conceptual schematic). \textbf{b}, Five-generation fixed-target radial map for 80B tool-graph lineage L075, expanding outward from G0 to G4 with 24 targets per ring and darker sectors for passes; errors below report final-0.6 s root mean square (RMS) distances on target 03. \textbf{c}, New-target distributions of final deployment $D$, retrospective best single version $B$ and historical union $U$ across 228 archives in three 14B conditions; points denote archives, half-violins show density, bars indicate interquartile ranges and diamonds mark means. \textbf{d}, Original versus shared-selector pass counts on the same fresh targets ($N=384$) across 80B conditions. \textbf{e}, Four deterministic simulation tasks and their core readouts (3D models are illustrative schematics).}\label{fig:1}
\end{figure}

Lineage L075 from the 80B tool-graph extension vividly demonstrates how severe $B-D$ dormancy can become. Its G2 controller passed 18 of 24 fixed targets, yet two handovers later the deployed G4 revision passed none. Archived trajectories on target 03 show that G4 neither crashed nor diverged wildly: during the 1.2--1.6 s early window, G4 achieved a position RMS error of 25.1 mm, just inside the 26 mm ceiling, only to overshoot afterward and settle at 32.8 mm RMS over the final 0.6 s, well outside the 20 mm limit. Archived G2, by contrast, glided smoothly through both windows to hold 12.6 mm RMS (Fig. 2a,b). The program ran cleanly from start to finish; failure unfolded silently in physical motion.

Applying TENET's independent validation selection without peeking at any of the 24 original targets, eight separate validation targets identified G2 directly. Locked before blind testing, G2 passed 17/24 fresh targets on the original plant and 15/24 after redrawing plant parameters, whereas deployed G4 scored zero on both panels. Three additional original targets passed only at G1, giving $U=21$, $B=18$ and $D=0$ (Fig. 2c).

Comparing source code revealed differences across five control parameter groups: tip mass, periodic force compensation, feedback gain, damping ratio and movement duration. Starting from G4 as a template, we substituted every binary combination of these five G2 settings across all 32 configurations in the same simulator (Fig. 2d; these 3,960 parameter and verification replays are counted separately from the primary archive ledger). Restoring feedback gain alone rescued target 03 at 17.7 mm RMS yet passed only 2/24 original targets; restoring mass alone passed 9/24; combining mass and gain jumped to 18/24 while losing target 03 at 20.3 mm RMS; adding periodic force compensation climbed to 21/24. Across 96 independently drawn fresh targets, those four configurations passed 1, 42, 70 and 75 targets, respectively. Strikingly, restoring mass and gain matched restoring all five G2 settings at 18/24 passes, yet the two configurations shared only 15 successes and diverged on six targets. Inspecting target 03 alone understated mass correction, whereas aggregate score alone concealed six discordant outcomes. This post hoc substitution isolates parameter causality in one program without revealing why the coding agent originally altered those values (Supplementary Note 12).

\begin{figure}[!htbp]
\centering
\includegraphics[width=\textwidth,height=0.68\textheight,keepaspectratio]{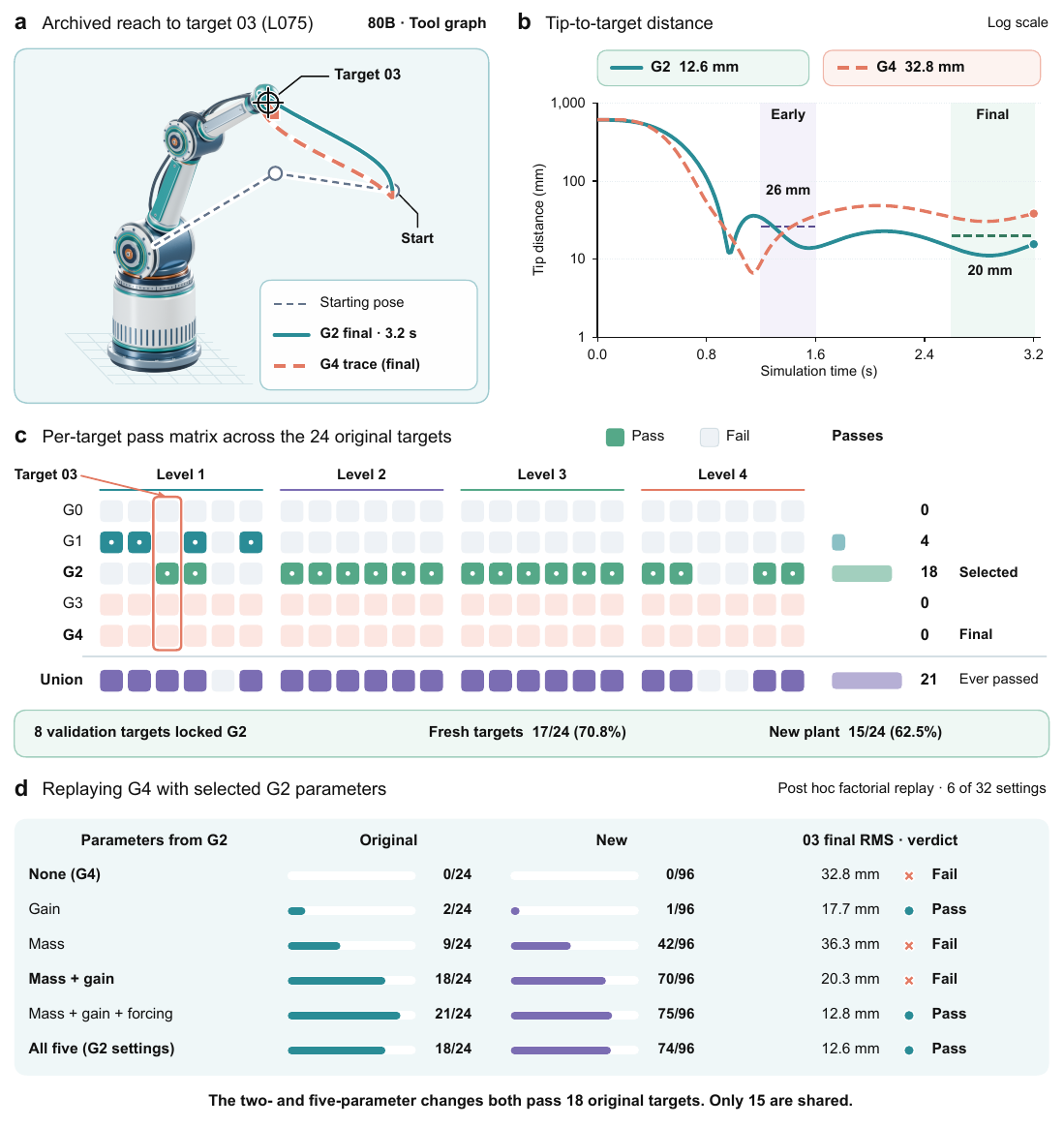}
\caption{\textbf{How a verified reach disappears across program revisions.} \textbf{a}, Archived 3D trajectories on target 03 for 80B tool-graph lineage L075 alongside the final G2 arm pose. \textbf{b}, Instantaneous tip-to-target distance on a logarithmic axis, with dashed lines marking window-wide RMS limits for the early (26 mm) and final (20 mm) intervals and measured final-0.6 s RMS errors above (G2, 12.6 mm; G4, 32.8 mm). \textbf{c}, Generation-by-generation pass matrix across 24 original targets grouped by four strength levels (rows show delivered snapshots, bottom row shows the 21-target union and target 03 is outlined), with blind test scores for validation-selected G2 below. \textbf{d}, Six representative configurations from the 32-combination factorial substitution of G2 parameters onto G4 across the 24 original targets, 96 fresh targets and target 03 final RMS with full pass verdicts (3,960 additional replays counted separately).}\label{fig:2}
\end{figure}

\subsection{Catalogue filtering versus deployment gating}

To determine which governance layer of TENET actually protects capability at population scale, five successive coding agents handed over controllers for a three-joint robotic arm in MuJoCo\cite{mj}. Each generation layered progressive physical and interface shifts: G0 began with a 0.10 kg payload and angles in radians; G1 raised payload mass and switched angles to degrees; G2 added sinusoidal lateral forcing, swapped input channels and switched target coordinates to millimetres; G3 introduced absolute forearm-angle sensing and lowered actuator torque ceilings; and G4 combined all changes with redrawn parameters (Supplementary Note 2). Every generation opened in an isolated session with frozen model weights, and after all five handovers concluded, every deployed snapshot was replayed on the same 24 hidden G4 targets per lineage.

Our two studies contrasted partial versus deployment-gated TENET. In the 76-lineage 14B primary study using Qwen2.5-Coder-14B-Instruct\cite{qwen2}, TENET activated only Layer 1 catalogue filtering: the engine filtered inheritable entries by prior development checks and recursively verified dependencies, yet still allowed the current session to deploy an unchecked submission. Without deployment gating, TENET stayed tightly bunched with the skill library and tool graph (Fig. 3a): TENET solved exactly 246 of 1,824 targets (13.5\%) at both G0 and G4, yet per-target flow revealed intense hidden turnover as G4 forfeited 143 initial successes and gained 143 different ones (Fig. 3d). Of the 103 shared endpoint successes, 102 failed at least once in between, leaving only target 20 of lineage L026 uninterrupted across all five stages. The skill library and tool graph ended at 279 and 163 passes, while hindsight decomposition revealed massive dormant single-version competence: $B-D$ reached 323, 320 and 310 for TENET, the skill library and the tool graph, each exceeding its own final score (Fig. 3c). Filtering the retrieval catalogue alone could not stop unchecked new submissions from overwriting working predecessors.

In the 16-lineage 80B scaling extension using Qwen3-Coder-Next\cite{qwen3}, we raised budgets while activating TENET's Layer 2 deployment gating and automatic fallback: new candidates had to pass development checks to replace the incumbent, and the engine fell back to a session-start approved snapshot if no valid replacement was chosen, whereas the skill library and tool graph accessed the same helper utilities without mandatory rollback. TENET finished at 145/384 (37.8\%), far ahead of the skill library at 74 and the tool graph at 29 (7.6\%, Fig. 3b). Yet archive union coverage $U$ remained nearly identical across all three systems at 172, 167 and 168. Applying equation~(\ref{eq:6}) to the 116-target gulf between TENET and the tool graph revealed that 96 targets stemmed directly from the asymmetry in $B-D$ selection loss, 104 versus 8, while only 20 reflected best single version $B$ (153 versus 133). Deduplication confirmed how gating operated: TENET's 71 valid submissions mapped to just 34 distinct programs, with 37 automatic fallbacks across 10 lineages reusing earlier versions at G4 to supply 97 of its 145 final passes. At the same time, lineage L021 preserved a zero-scoring controller across all five stages, and no arm submission across either study invoked a registered ancestor subroutine (Supplementary Fig. 1, Supplementary Note 3). Because model scale, budgets and fallback rules changed together, isolating the causal effect of gating requires counterfactual replay on the frozen archives.

Tracking every adjacent handover transition from pass to failure reinforced why TENET requires physical verification rather than mere executability checks: controllers ran cleanly without raising an error yet violated physical thresholds in 1,685 of 1,870 adjacent losses in 14B and 254 of 299 in 80B, with missing submissions and runtime exceptions forming a small minority and individual targets able to fail repeatedly. Parsing all 1,753 distinct programs into Python abstract syntax trees yielded 1,740 location-stripped trees and 504 numeric-masked structures, uncovering 37 adjacent program pairs that altered only numeric literals, 13 of which lost at least one previously solved target. Checking whether code runs misses silent physical degradation almost entirely (Supplementary Note 12).

\begin{figure}[!htbp]
\centering
\includegraphics[width=\textwidth,height=0.68\textheight,keepaspectratio]{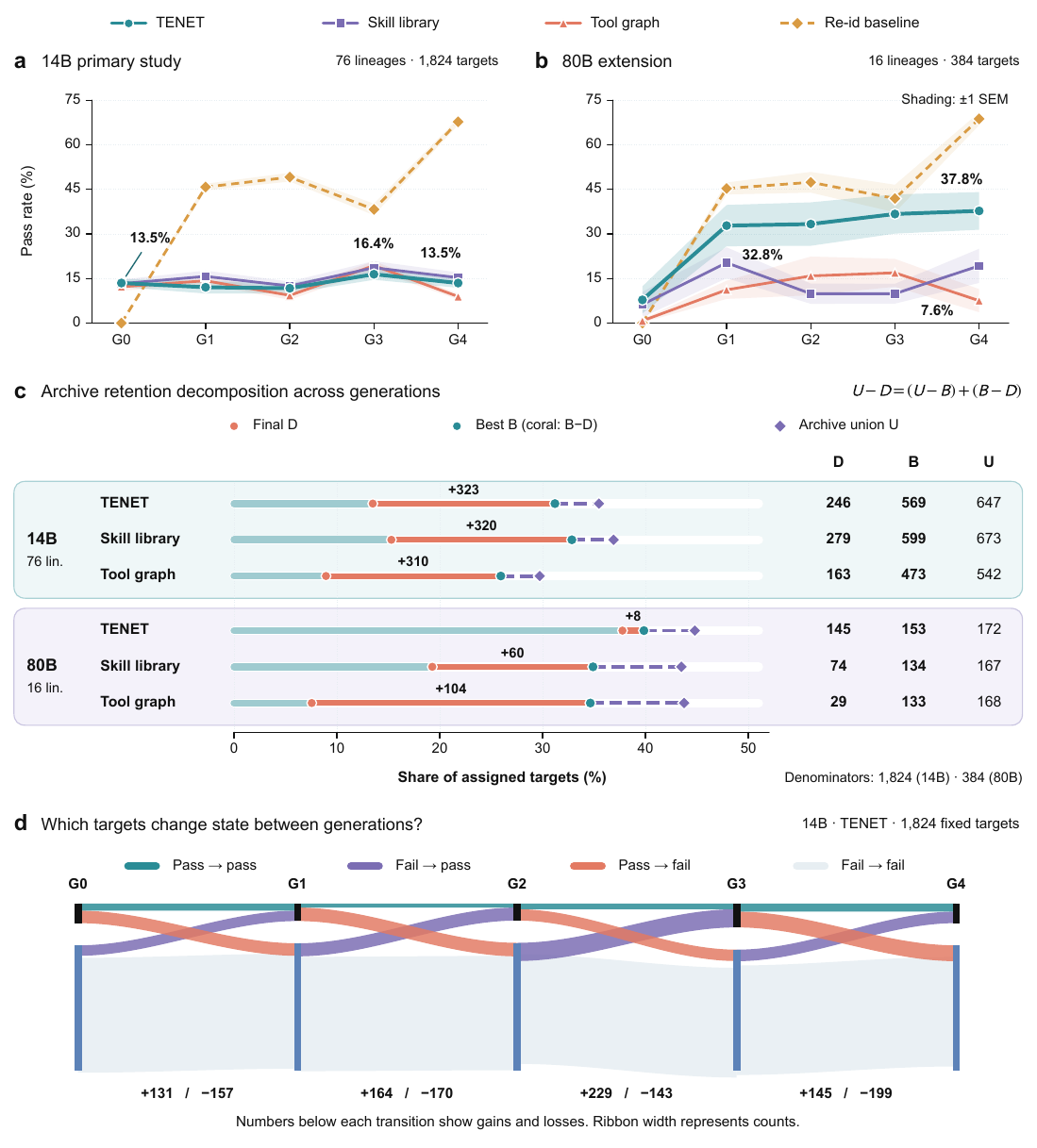}
\caption{\textbf{Target turnover, archive decomposition and silent regression across five generations.} \textbf{a,b}, Fixed-target pass rates across generations in the 14B primary study (76 lineages, 1,824 targets per condition) and 80B extension (16 lineages, 384 targets), with shading showing one standard error across lineages and deterministic re-identification as an engineering reference. \textbf{c}, Retention decomposition on fixed targets: coral circles denote final deployment $D$, teal circles denote retrospective best single version $B$ and violet diamonds denote historical union $U$, with solid coral segments marking selection loss $B-D$, dashed violet segments marking single-version gap $U-B$ and right-hand columns listing exact pass counts. \textbf{d}, Alluvial state-transition flow across adjacent generations for the 1,824 fixed targets in 14B TENET, with ribbon widths scaled to target counts and per-step gains and losses below.}\label{fig:3}
\end{figure}

\subsection{Validation selection and per-handover continuity gating}

To isolate the causal leverage of deployment gating free from model-scale or budget confounding, we intervened exclusively at the deployment gate of every frozen archive: holding every submitted line of code, model weight and physical plant fixed, we ran each distinct archived version on eight independent validation targets, selected the top scorer with ties broken in favour of the more recent submission, locked that choice before scoring\cite{guyon,holdout}, and tested the chosen controller on 24 fresh targets on the original plant followed by 24 targets under newly drawn plant parameters (Fig. 4a).

Blind evaluation confirmed our mechanistic diagnosis. In 14B, where all three architectures originally lacked deployment gating, uniform eight-target selection lifted TENET, the skill library and the tool graph in tandem from 256, 283 and 168 passes to 543, 583 and 440 on fresh original-plant targets, leaving relative gaps nearly unchanged. In 80B, by contrast, already-gated TENET edged from 155 to 161, the skill library climbed from 79 to 151, and the ungated tool graph surged from 28 to 143, collapsing TENET's apparent lead over the tool graph from 127 targets (33.07 percentage points) to 18 targets (4.69 percentage points). The paired gap reduction reached 28.39 percentage points (95\% bootstrap interval 16.15 to 41.93; Holm-adjusted $P=0.00098$ across four primary contrasts). Carrying those identical locked selections onto newly drawn plant parameters produced the same convergence, shifting TENET versus tool graph from 137 versus 23 to 136 versus 121 (Fig. 4b--d, Supplementary Note 4). Even after uniform selection, deterministic re-identification passed 263/384 fresh original-plant targets in 80B, exceeding all three agent configurations.

Across additional validation panels for the 80B tool graph, increasing validation from one to eight targets per version raised mean fresh-target pass rate from 23.07\% to 37.08\%. Verification evidence already logged during development proved almost as effective: across 1,536 targets spanning four redrawn parameter sets, simply deploying the latest snapshot that passed a historical development check lifted the 80B tool graph from 80 recorded passes to 464, approaching the 494 achieved by fresh eight-target selection (Supplementary Fig. 2). Even when total validation cost was strictly equalized at 60 simulations per archive on an independent test bank, the 80B gap between TENET and the tool graph still shrank from 29.69 to 4.57 percentage points (Supplementary Note 5). This counterfactual proof pinpoints TENET's operative lever: turning verification records into an enforceable deployment gate, rather than merely storing them in a catalogue.

\begin{figure}[!htbp]
\centering
\includegraphics[width=\textwidth,height=0.68\textheight,keepaspectratio]{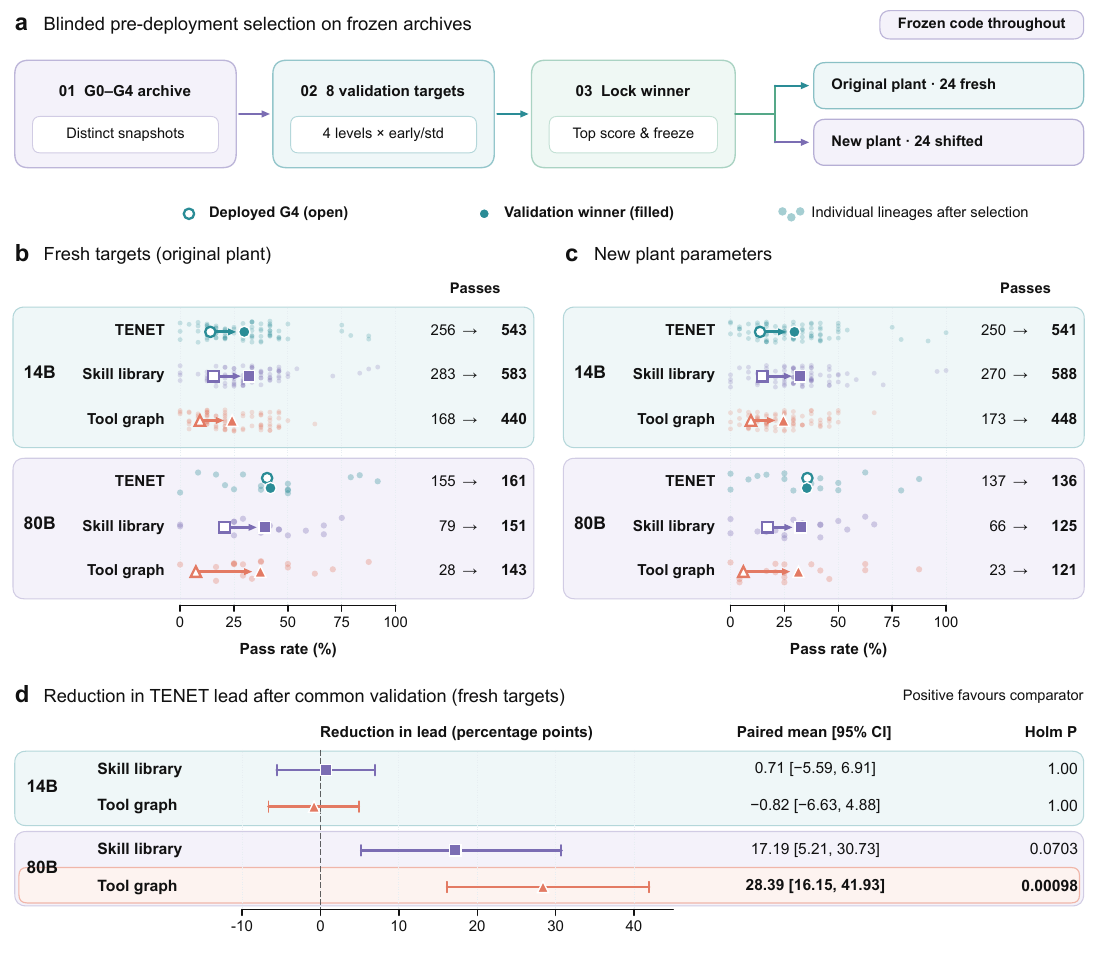}
\caption{\textbf{A shared validation selector reshapes inter-architecture gaps without modifying code.} \textbf{a}, Protocol for frozen-archive locking, eight-target validation selection and blind evaluation across original and redrawn plants. \textbf{b,c}, Deployment pass rates before (open symbols) and after (filled symbols) uniform selection on fresh original-plant and redrawn-parameter targets, with faint dots showing post-selection lineage rates and columns listing total passes. \textbf{d}, Paired gap reduction (deployed TENET lead minus post-selection lead, positive when comparators gain more) on fresh original-plant targets; points and lines show means and 95\% bootstrap intervals across 76 or 16 lineages, with Holm adjustment over four two-sided sign-flip tests.}\label{fig:4}
\end{figure}

Maximizing total validation score alone can still silently discard earlier wins\cite{regtest,human,progress,negflips}. Letting $S_4$ and $S_{\mathrm{new}}$ denote the target sets passed by deployed G4 and a replacement version, net change equals newly solved targets minus lost prior successes:

\begin{equation}\label{eq:7}
|S_{\mathrm{new}}|-|S_4|=|S_{\mathrm{new}}\,\backslash\, S_4|-|S_4\,\backslash\, S_{\mathrm{new}}|
\end{equation}

\begin{figure}[!htbp]
\centering
\includegraphics[width=\textwidth,height=0.68\textheight,keepaspectratio]{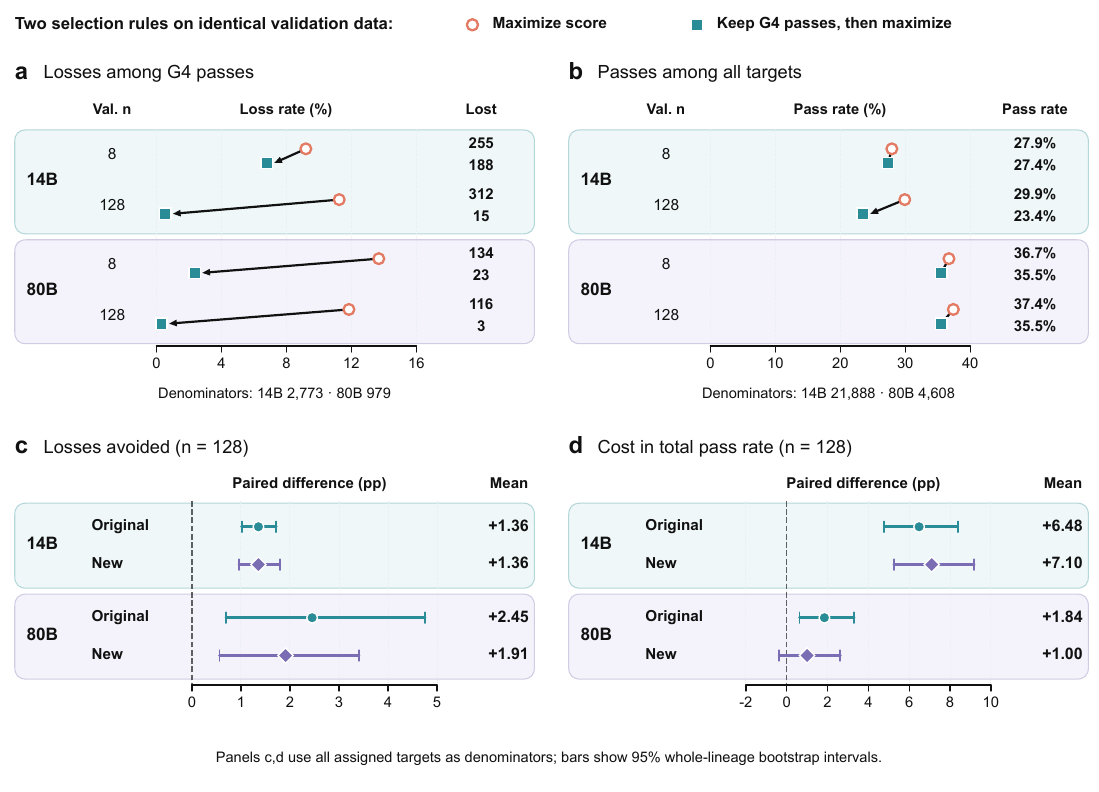}
\caption{\textbf{Protecting prior successes carries a quantifiable score cost.} \textbf{a,b}, Both selection rules inspect identical 8-target or 128-target validation sets, comparing unconstrained score maximization (open circles) against first requiring every G4 validation pass to survive (filled squares). On fresh targets under the original plant, \textbf{a} conditions on G4 passes (2,773 in 14B, 979 in 80B) whereas \textbf{b} spans all assigned targets (21,888 or 4,608), with right-hand labels reporting lost targets and pass percentages. \textbf{c,d}, Effects at 128 validation targets per version across all assigned targets, contrasting avoided losses (+1.36 and +2.45 pp original, +1.36 and +1.91 pp new) with pass-rate cost (+6.48 and +1.84 pp original, +7.10 and +1.00 pp new): points show lineage means (averaged across three conditions within each of 76 or 16 lineages) with paired 95\% bootstrap intervals. `New' denotes four newly drawn plant-parameter sets.}\label{fig:5}
\end{figure}

Behind the 80B tool graph's net gain of 115 passes (28 to 143) lay 127 newly solved targets offset by 12 lost G4 successes. Adding constrained backward-compatibility gating to TENET's selector requires any replacement to preserve all incumbent validation passes before maximizing total score\cite{safer}. For a fixed archive evaluated on balanced independent validation strata, this rule yields an exact one-sided 95\% upper bound on joint regression probability that drops from 42.18\% at 8 validation targets to 3.37\% at 128 targets (Supplementary Note 6). On a separate fresh-target panel at 128 validation targets per version, constrained gating slashed lost G4 passes from 312 to 15 in 14B and from 116 to 3 in 80B, lowering overall pass rate by 6.48 and 1.84 percentage points (Fig.~\ref{fig:5}), while substantially outperforming random controls matched for replacement frequency (Supplementary Note 6).

Extending the analysis across all five handovers exposes why endpoint scoring misses mid-lineage dark ages. Counting every target that fails at any generation after an earlier pass as interrupted ($I$), and denoting those later recovered by G4 as $R$, links continuity directly to historical coverage:

\begin{equation}\label{eq:8}
I=U-D+R
\end{equation}

Comparing only G0 and G4 omits all $R$ temporarily broken tasks. Restricting each handover strictly to versions submitted up to that stage, we contrasted two paths forced to share identical first and final deployments: one protected the first non-empty submission's validation passes at every handover, while the other delayed that constraint until the final step. On sequence target 56 of 14B skill-library lineage L053, both paths opened with G0 and closed with G4, yet delayed protection routed G1--G3 through G1 and broke the target for three consecutive generations while per-handover protection held G0 intact through G4. Across all endpoint-passing assignments on fresh sequence tests, per-handover protection cut temporary losses from 419 to 7 among 3,770 tasks in 14B and from 30 to 0 among 634 tasks in 80B (Fig. 6a,b).

Strengthening the gate to protect each incumbent's validation passes at every handover yields an analytical path-wide guarantee via Sperner's theorem: on a fixed archive with 128 balanced independent validation targets, the one-sided 95\% upper bound on a fresh target suffering any mid-lineage interruption is 3.67\% (Supplementary Note 11). Relative to score-only selection across 96 sequence test targets, per-handover incumbent protection cut total ever-interrupted targets from 618 to 22 in 14B and from 269 to zero in 80B, at a final pass-rate cost of 6.44 and 6.36 percentage points (Fig. 6c,d). Viewed as continuous survival, recorded deployment retained fewer than half of G0 successes uninterrupted after just one handover in 14B and two in 80B, whereas 128-target incumbent protection preserved 2,812/2,830 (14B) and 217/217 (80B) uninterrupted through all four handovers; because survival stayed far above 50\%, we do not extrapolate median persistence beyond the observed window (Supplementary Notes 11 and 12).

\begin{figure}[!htbp]
\centering
\includegraphics[width=\textwidth,height=0.68\textheight,keepaspectratio]{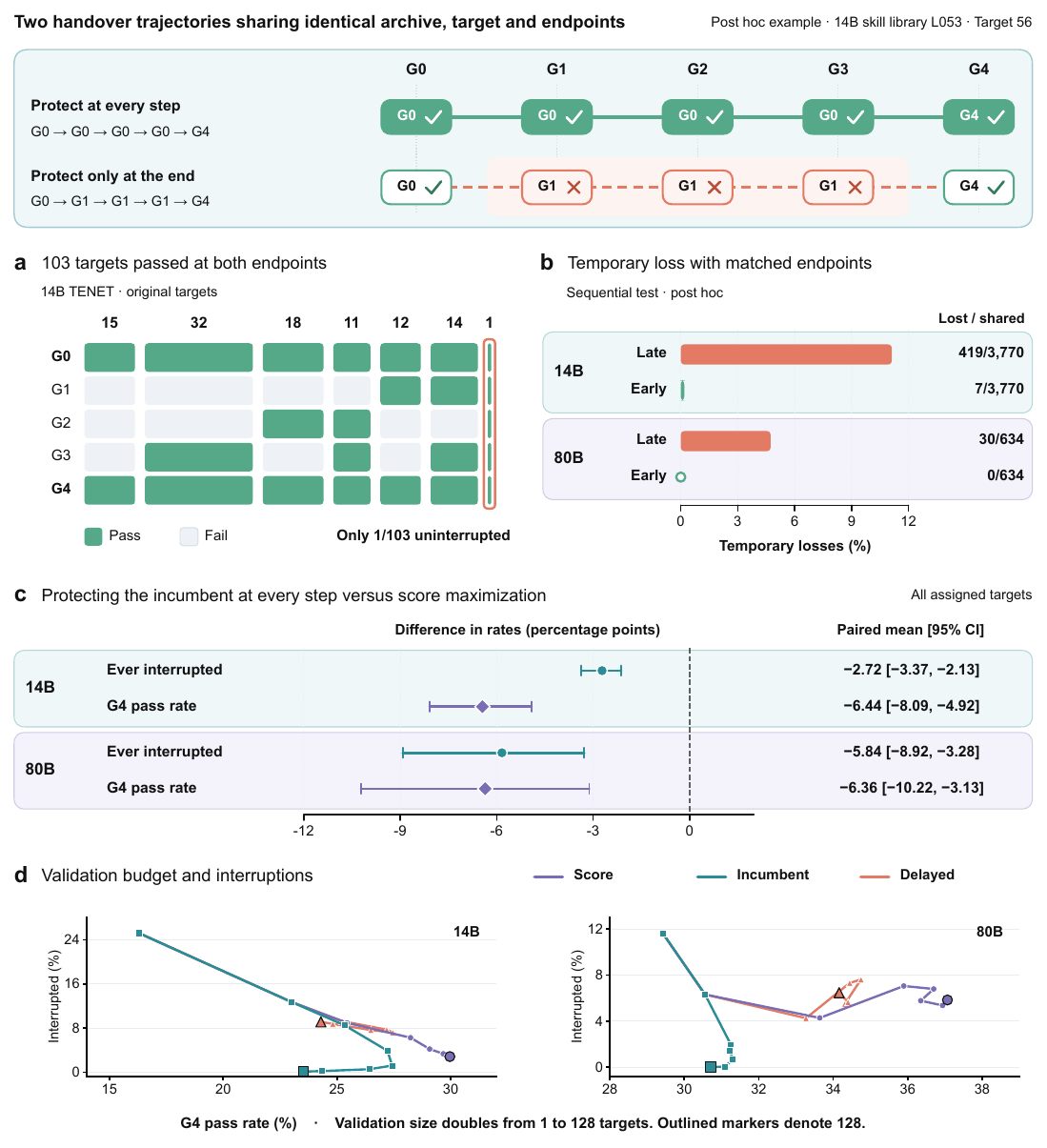}
\caption{\textbf{Identical first and final deployments can conceal starkly different intermediate histories.} Top, retrospective single-target contrast on sequence target 56 in 14B skill-library lineage L053 showing deployed revisions across G0--G4. \textbf{a}, Breakdown of the 103 shared endpoint passes in 14B TENET on original fixed targets by intermediate outcomes, showing only one uninterrupted five-generation pass. \textbf{b}, Temporary mid-lineage losses under delayed versus per-handover initial protection on fresh sequence tests, conditioned on endpoint success. \textbf{c}, Net effects of per-handover incumbent protection minus unconstrained score selection across all assigned tasks (paired means and 95\% bootstrap intervals). \textbf{d}, Validation-budget trajectories tracing eight doubling prefixes (1 to 128 targets in stored order) across final pass rate and interruption rate, with black outlines marking 128 targets; an interruption is any failure following a pass.}\label{fig:6}
\end{figure}

\subsection{Orthogonal operating cues collapse dispatch shortcuts}

The single-version gap $U-B$ in equation~(\ref{eq:6}) asks whether routing across multiple archived controllers can safely exceed the best single version $B$. Using a researcher-authored dispatcher retaining up to four archived snapshots per archive and selecting the nearest match to each task's public actuator torque limits, dispatch outperformed single-version validation selection on the benchmark's four matched operating cells by 3.13 (14B) and 8.38 (80B) percentage points because tighter torque limits originally co-varied monotonically with heavier loads and disturbances.

\begin{figure}[!htbp]
\centering
\includegraphics[width=\textwidth,height=0.68\textheight,keepaspectratio]{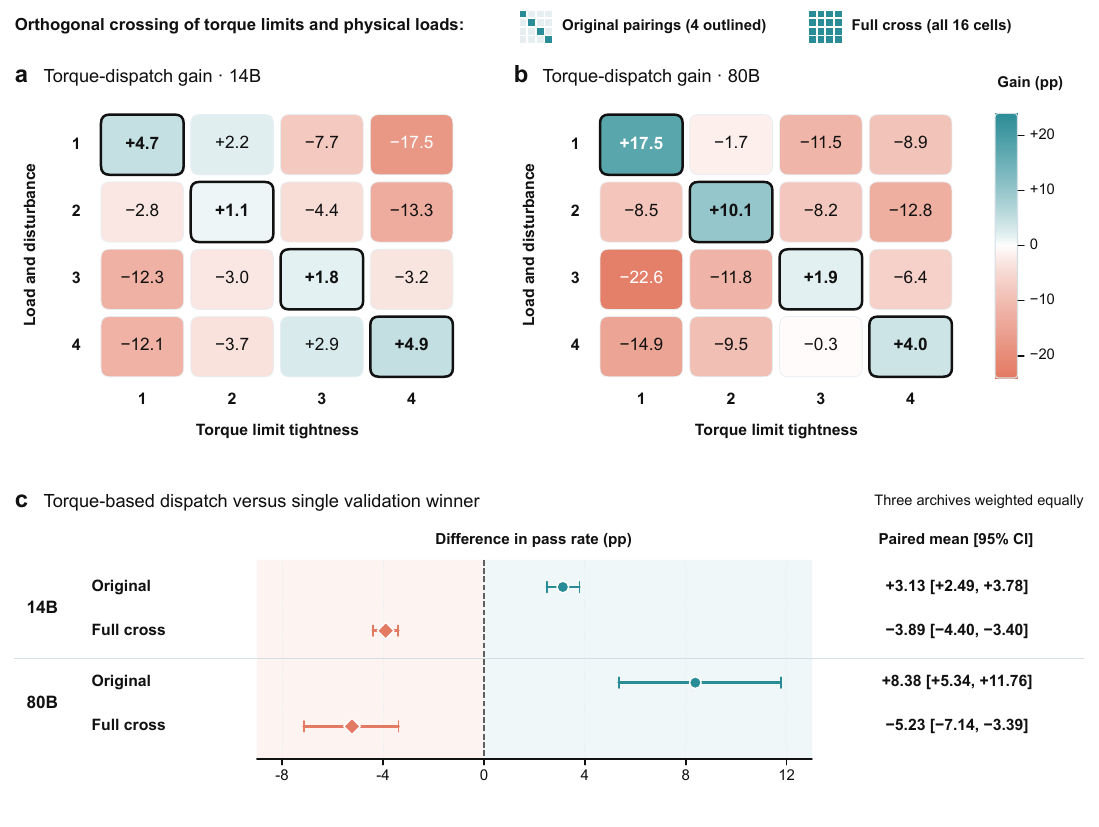}
\caption{\textbf{Crossing loads with torque limits reverses the dispatch advantage.} \textbf{a,b}, Difference in success rate (percentage points, pp) between torque-based dispatch and the single validation winner. Load and disturbance increase downwards and torque limits tighten to the right. Outlined diagonal cells mark the original benchmark pairings (all four positive in both studies, whereas all 12 off-diagonal cells turn negative in 80B down to $-$22.6 pp and two off-diagonal cells remain positive in 14B). Each cell contains 12 targets per lineage and archive. \textbf{c}, Paired means and 95\% bootstrap intervals across 76 (14B) and 16 (80B) lineages after averaging the three archives equally within each lineage. The full cross weights all 16 cells equally, including the four outlined pairings, reversing gains from +3.13 to $-$3.89 pp (14B) and from +8.38 to $-$5.23 pp (80B).}\label{fig:7}
\end{figure}

Orthogonalizing all four torque-limit vectors against all four physical load levels severed that accidental pairing: averaged equally across all 16 crossed cells, dispatch reversed to $-$3.89 (14B) and $-$5.23 (80B) percentage points. All 12 off-diagonal cells turned negative in 80B, dropping as low as $-$22.6 percentage points, whereas two remained positive in 14B (Fig.~\ref{fig:7}). Holding controller and target fixed, changing torque limits alone altered verdicts in only 26 of 56,736 comparisons. An exact uniform-crossing permutation bound shows that dispatch cannot deviate from random permutation by more than 0.0463 (14B) and 0.0082 (80B) percentage points, compared with observed values of +0.0171 and $-$0.0027 percentage points (Supplementary Note 6), confirming that the original dispatch gain rested on a benchmark-embedded load shortcut.

\subsection{Cross-domain stress tests of TENET pillars and limits}

\begin{figure}[!htbp]
\centering
\includegraphics[width=\textwidth,height=0.68\textheight,keepaspectratio]{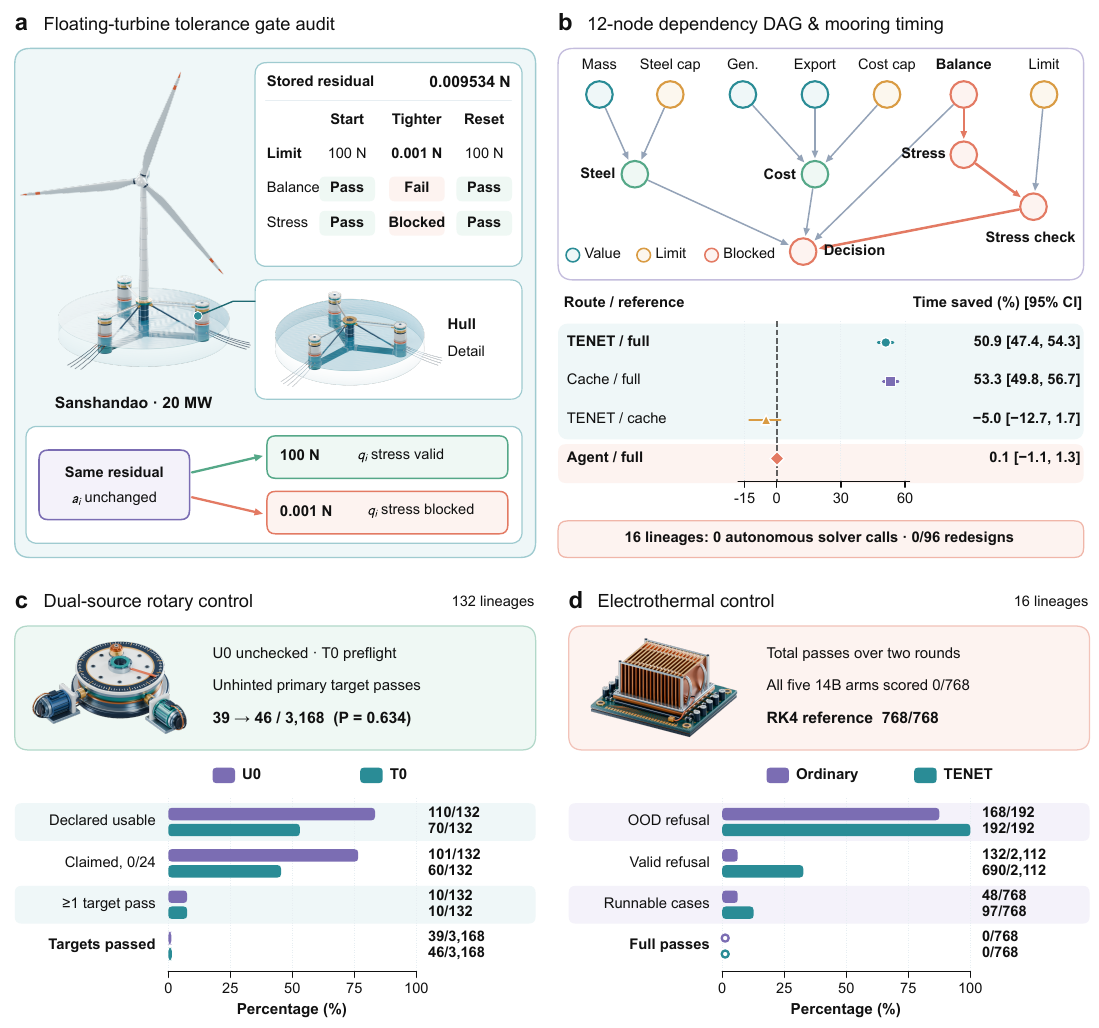}
\caption{\textbf{Three additional engineering workloads stress-test TENET's formal pillars and empirical boundaries.} \textbf{a}, Qualification switching for an identical 0.009534 N archived equilibrium residual across 100 N, 0.001 N and restored 100 N tolerances in the Sanshandao 20 MW floating wind-turbine benchmark. \textbf{b}, Twelve-node computation and qualification dependency graph alongside blinded mooring-timing crossover savings (points and lines show fractional time saved and 95\% bootstrap intervals). \textbf{c}, Dual-source rotary control across 132 paired lineages without combination hints comparing preflight off versus on (39 versus 46/3,168 passes, $P=0.634$). \textbf{d}, Two-round totals across 16 transient electrothermal lineages, counting refusals by stage call and runnable or passed cases by complete task (all five agent arms 0/768 versus 768/768 for the engineering reference). 3D devices are illustrative schematics.}\label{fig:8}
\end{figure}

While the robotic-arm experiments dissected version selection and continuity gating, three independent deterministic engineering workloads isolated TENET's remaining three formal pillars, namely orthogonal dual-hash replay, semantic interface preflight with immutable loading and applicability-domain refusal, while demarcating where formal provenance ends and end-to-end physical task solving begins (Fig.~\ref{fig:8}).

In the Sanshandao 20 MW floating wind-turbine benchmark, we directly tested equations~(\ref{eq:3})--(\ref{eq:4}) and incremental DAG replay (Fig. 8a,b). An archived hydro-mooring equilibrium solve held a force residual of 0.009534 N. Tightening the acceptance tolerance from 100 N to 0.001 N left computation hash $a_i$ unchanged while flipping qualification hash $q_i$ to block downstream structural-stress approval along a 12-node dependency graph without disturbing independent mass/steel or cost branches; restoring 100 N re-authorized the stored result without recomputation, reproducing all 168 node records while cutting contract invocations from 161 to 45. In blinded crossover timings on prescribed change sequences, TENET saved 50.9\% of full recomputation time versus 53.3\% for ordinary caching (relative difference $-$5.0\%, 95\% interval $-$12.7\% to 1.7\%). On 96 autonomous agent handovers, however, no physical solver was triggered and none produced an accepted redesign or a complete infeasibility certificate (Supplementary Note 8).

In dual-source rotary control, we directly tested semantic interface preflight and immutable content-digest loading (Fig. 8c). Across 132 unhinted paired lineages, enabling declared interface preflight cut lineages claiming usability while passing zero hidden targets from 101 to 60, yet total passes rose only from 39 to 46 of 3,168 targets (paired $P=0.634$), missing the 0.01 threshold of the original sequential plan. In a secondary loading handover introducing a one-revision lag hazard, TENET's immutable content-digest lookup loaded all 21 available recommended revisions versus only 9 of 21 under mutable logical names, yet loading fidelity alone did not translate into higher task pass counts (Supplementary Note 7).

In transient electrothermal control, we directly tested applicability-domain contract $A$ (Fig. 8d, Supplementary Fig. 3). Contract-equipped TENET agents correctly refused all 192 unsupported out-of-domain stage calls and doubled runnable complete problems from 48 to 97, while falsely refusing 690 of 2,112 valid in-domain calls. Physical output auditing explained why complete task solving still stalled: across 6,336 required peak-power predictions, TENET met tolerance on 4,201 (ordinary library 3,444), yet met tolerance on only 5 of 6,336 peak temperatures (ordinary library 0), leaving all five 14B agent arms at 0/768 complete passes versus 768/768 for the deterministic engineering solver (Supplementary Note 9). Together, these three engineering benchmarks draw a crisp boundary: TENET reliably enforces provenance, precise invalidation, interface hygiene and domain refusal, yet cannot conjure physical modelling insight when the underlying agent fails to solve the governing equations.

\section{Discussion}\label{sec:discussion}

The Ship of Theseus asks whether a vessel remains the same after every plank has been replaced. For autonomous agents handing over control software, that paradox sharpens into an operational test: can a successor reproduce yesterday's verified physical operation under the same conditions? Two generations each scoring 246 while sharing only one uninterrupted five-generation success prove that aggregate scores cannot answer that question. Conversely, a source file untouched for years loses its authorization the moment external acceptance tolerances tighten.

Taken together, our experiments define TENET's exact place in evolving AI systems: it is not a code-synthesis engine competing to invent better algorithms, but an executable contract and governance kernel that makes cross-generation knowledge verifiable, auditable and rollback-safe. Separating archival retrieval, deployment selection and code generation reshapes how self-evolving systems must be benchmarked. Automated discovery and program-search frameworks routinely populate repositories with diverse candidate procedures\cite{funs,dg,global}, allowing large terminal gaps to arise purely from whether a deployment gate enforces verification and rollback. Caution runs both ways: uniform validation narrowed the 80B gap (from 33.07 to 4.69 percentage points) while leaving 14B gaps largely unchanged, so shared selection neither proves archive equivalence nor predicts what successors would synthesize if inheritance rules were changed from generation zero. Our crossed-factor experiment adds a second warning: whenever validation and test banks share a hidden environmental correlation, larger test sets simply reward the same shortcut\cite{shortcut}.

The scope of our evidence requires explicit boundaries. Capability here denotes reproducible success on deterministic physical simulations rather than calibrated hardware validation\cite{valid}. Sequential replay granted every handover access to terminal-environment validation targets that early online sessions did not possess, the two model configurations overlapped on 16 lineages, the original rotary gate failed its prespecified threshold, and the 32-configuration parameter substitution probed a single retrospectively chosen lineage. Prospective randomized trials that independently assign TENET's catalogue access and deployment fallback under a fixed model, budget and plant, sealing fresh targets before each handover while recording subsequent synthesis, are needed to test how protecting legacy capabilities alters future code invention.

Human technical civilization crossed into cumulative evolution by pairing artifacts with executable specifications, units, tolerances and checks that let strangers inherit verified operations without inheriting the inventor's mind. For the next practitioner entering an automated laboratory, the Ariadne's Thread woven by TENET links each past success directly to the exact revision, operating domain and verification evidence that earned it. Following that thread can recover a working controller from dormant storage, yet if a scientific observation occurs only once, restoring an old program afterward never brings back the experiments missed during the silent generations in between.

\section{Methods}\label{sec:methods}

\subsection{Design and provenance}

The original sequential protocol tested dual-source rotary control first and conditioned confirmatory analysis of the multi-generation robotic arm on that gate. Because the two-sided rotary test missed its prespecified threshold ($P=0.634$ against 0.01), we organize the manuscript from TENET's formal architecture through the robotic-arm selection mechanisms to cross-domain pillar stress tests while preserving the original sequential verdict and all unmet criteria. The floating-turbine and electrothermal studies ran independently. Supplementary Notes 2 and 7--10 detail the scope of original plans and local archives, and Supplementary Table 42 maps original task identifiers to manuscript sections. Neither the 80B extension nor subsequent frozen-archive replays were publicly preregistered.

Each lineage is fixed by a deterministic set of environment seeds, pairing competing handover conditions within one archive per lineage on identical target panels. Relay sessions started cleanly with access to prior artifacts governed strictly by condition and frozen model weights throughout. Offline replays read only actually delivered snapshots, including automatic fallbacks, and excluded internal development drafts. Initial uniform selection was designed after inspecting original scores, followed sequentially by validation sensitivity, logged-check reuse, retention constraints, context dispatch and the complete orthogonal cross. Sequential path comparisons were designed after observing mid-lineage interruptions; switching-frequency controls and the analyses in Supplementary Note 12 were post hoc.

\subsection{Executable records and replay equivalence}

Equations~(\ref{eq:1})--(\ref{eq:4}) formalize TENET's state-aware composition condition and orthogonal dual-hash provenance identities. On a finite directed acyclic graph of deterministic operators and verifiers with complete canonical inputs, uncorrupted caches and collision-free digests, topological induction proves that incremental execution reusing cached outputs solely on matching digests yields bit-identical numerical outputs and qualification verdicts to full recomputation (complete proof and synthetic interface counterexamples in Supplementary Note 1). Individual empirical workloads implemented specific subsets of this specification.

\subsection{Model conditions and handover}

The primary three-joint robotic-arm study ran 76 paired lineages using Q4\_K\_M quantized Qwen2.5-Coder-14B-Instruct (14B). Five relay conditions exposed the previous deployment, searchable text records, a callable skill library, a typed tool dependency graph or the TENET catalogue. TENET filtered inheritable entries by latest development checks and recursively verified dependencies while still allowing the current session to deliver an unchecked submission. Two continuous single-session controls pooled the five roles' total budgets into one uninterrupted session: one started directly in the terminal environment, and the other let the agent choose when to advance to the next task stage. Checkpoints were saved every 3,000 output tokens, carrying forward the last choice if a session ended early.

The scaling extension ran Q4\_K\_M quantized Qwen3-Coder-Next (80B total parameters, approximately 3B active per token) on 16 of these 76 lineages, retaining the skill library, tool graph and TENET while adding a raw code library without unit or sensor-conversion helpers. Here TENET required new candidates to pass development checks and automatically fell back to the session-start approved version if no valid selection was made (Supplementary Note 3). Per-role limits for 14B and 80B were 6 and 8 model calls, 18,000 and 36,000 input tokens, and 3,000 and 4,500 output tokens, respectively, with up to 16 development simulation requests per role, temperature 0.2 and nucleus threshold 0.95 in both studies.

\subsection{Controller execution and scoring}

Controllers ran inside a restricted numerical Python subset exposing vector operations, inverse kinematics, a public feedback servo with gravity and external-force compensation, and versioned function calls. Each successive role could execute one 2-s fixed-pose fixture measurement within its physics budget. The deterministic reference estimated mass and sinusoidal force coefficients by least squares from an in-phase sweep and fed them into the public servo, calibrating at the second of four G4 strength levels without recalibrating on fresh test panels.

Simulations executed in MuJoCo 3.3.7 with 4-ms integration steps and 20-ms control intervals over 3.2 s. Qualification over the final 0.6 s required tip RMS error at most 20 mm, maximum tip error at most 30 mm and joint-speed RMS at most 0.20 rad s$^{-1}$. Half of all tasks additionally required RMS error at most 26 mm during the 1.2--1.6 s early window. Every task required peak absolute joint speed at most 8 rad s$^{-1}$, zero substep contacts, joint and actuator compliance, exact time-grid adherence and agreement with independent forward kinematics. Missing submissions, runtime exceptions and truncated trajectories counted as failures.

Each lineage comprised six fixed targets at each of four G4 strength levels, sharing exact goals, initial poses and noise realizations across conditions, alongside four contemporaneous diagnostic targets per stage and four prior-stage targets after G0 scored separately. An independent scorer reconstructed all criteria directly from archived trajectory arrays, accounting separately for assigned records, missing runs and reused trajectories (Supplementary Note 2).

\subsection{Frozen-archive replay and follow-up comparisons}

Arm replay encompassed 688 archives of five generational slots each, including engineering controls, totaling 1,358,528 simulation attempts in the primary workload ledger (Supplementary Table 38); the 3,960 additional L075 parameter-substitution and verification runs are counted separately. We verified source digests across all 1,753 distinct numerical programs, and all 460 non-empty program--target pairs sampled at fixed positions (including 116 passes) matched 100\% upon independent re-scoring. Each lineage's eight-target validation panel comprised one early-window and one regular target at each of four G4 strength levels, reusing scores across identical programs within an archive. After locking selection and task-schedule digests, each chosen version was evaluated on 24 fresh targets on the original plant and 24 targets under redrawn terminal-plant parameters (resampling targets, initial states and noise) without re-selection; original, validation and test identifiers were strictly disjoint.

Validation sensitivity generated 16 additional eight-target panels per lineage, scoring every subset of size one, two, four and eight and averaging within lineage and panel, alongside a candidate-pool restriction retaining only the two most recent distinct non-empty submissions on the two original replay test panels. The logged-guard comparison selected the latest submission whose most recent handover guard passed (defaulting to the latest non-empty submission) and fixed that choice across 96 new tasks spanning four redrawn plant-parameter sets. The two-target baseline used positions four and five of the initial eight validation tasks.

Backward-compatibility preservation drew a fresh stratified 128-target validation panel per lineage, using its first balanced block of eight for the small-sample contrast. The constrained rule restricted candidates to supersets of G4's validation passes before maximizing total score under identical tie-breaking, locking choices prior to generating 96 fresh same-plant tests and 96 tests across four redrawn parameter sets per lineage. Context-dependent dispatch partitioned the 128 validation trials across the four public torque-limit vectors, selected one winner per group and routed each fresh reach to the nearest vector in normalized units across two 96-trial test banks. The final crossed-factor experiment combined all four torque limits with all four load and disturbance levels, repeating 12 fresh targets per load level under every torque limit so the 48 original pairings nested inside all 192 crossed evaluations (Supplementary Note 6).

\subsection{Statistical analysis and additional engineering tasks}

The original arm protocol required five one-sided 99\% confidence bounds and a G3 lineage-coverage criterion (directions and unmet items in Supplementary Table 2). For initial frozen-archive replay on fresh original-plant targets, we computed TENET minus each comparator before selection minus the corresponding post-selection difference, keeping all assigned lineages in the denominator. Unless noted otherwise, 95\% confidence intervals are unadjusted percentile intervals from 20,000 paired whole-lineage bootstrap resamples\cite{boot}. Two-sided sign-flip permutation tests used the absolute mean difference, enumerating all sign patterns for 16 lineages and sampling 200,000 patterns with a plus-one correction for 76 lineages\cite{flips,perm}, assuming independent lineage differences symmetric about zero under the null. Holm adjustment controlled family-wise error across the four primary gap contrasts spanning both studies\cite{holm}; sign-flip tests do not substitute for randomizing models or handover rules.

Sequential path evaluation restricted selection at each handover strictly to programs submitted up to that stage and counted any pass followed by a subsequent failure (including temporary lapses) as an interruption. Reusing each version's 128-target validation scores, we locked six sequential selection paths per archive before generating 96 fresh test targets per lineage. Offline evaluation accesses the terminal environment throughout whereas early online sessions did not. Protection began at the first non-empty submission, using all assigned targets as denominators alongside a post hoc split separating temporary mid-lineage losses from failures persisting through G4 (Supplementary Note 11).

For supplementary mechanistic analyses, we paired adjacent generations by target identifier and separated missing submissions, runtime errors and post-execution threshold failures. All numerical programs were parsed into location-stripped Python abstract syntax trees and re-compared after replacing numeric literals with a common constant. On L075, all 32 binary combinations of five parameter groups were simulated on 24 original and 96 independently drawn fresh targets per configuration alongside 24 verification checks for each of five original snapshots. Continuous survival analyses tracked G0 passes until first failure without re-entry, and ordered doubling prefixes of the 128 validation targets were evaluated throughout on the original 96 sequence targets (Supplementary Note 12).

Dual-source rotary control spanned 132 paired lineages (24 targets per condition), checking declared input--output transforms across four angle and motor-sign conventions without combination hints in the primary contrast, while a second handover contrasted immutable content digests against mutable logical names lagging by one revision (Supplementary Note 7). Floating-turbine mooring analyses combined contract replay on archived equilibrium results with a separate blinded timing crossover executing quasi-static mooring solves\cite{moorpy,scipy}: each request sequence was timed three times per route to take its median, summed across sequences to compute fractional savings relative to full recomputation, and resampled 10,000 times by whole lineage. Transient electrothermal control spanned 16 lineages, two rounds of 24 questions and three independently reset stages per question, requiring joint correctness across numerical outputs, admissibility refusals and design selections (Supplementary Notes 8 and 9).

\backmatter

\bmhead{Data availability}

The de-identified task assignments, per-target scores, frozen numerical control programs, selection records, mechanistic transition tables, L075 substitution outputs and validation-budget prefix tables supporting the findings of this study are provided in the accompanying checksum-verified reproduction archive for peer review and will be deposited in a persistent public repository (Zenodo) upon acceptance\cite{repro}. Raw model conversation transcripts, full binary trajectory dumps and third-party language-model weights are excluded from public redistribution; auditing raw traces is available from the corresponding author upon reasonable request under controlled archive access. Source data underlying Figs. 2--8 are included in the accompanying reproduction archive and will be provided with the published paper.

\bmhead{Code availability}

All frozen-program replay, independent physical scoring, statistical inference, mechanistic analysis and figure-generation scripts supporting this study are provided in the accompanying checksum-verified reproduction package for peer review and will be released under an open-source licence with a versioned Zenodo DOI upon acceptance. Software versions and step-by-step reproduction instructions are documented in Supplementary Notes 10 and 12.

\bmhead{Acknowledgements}

We thank the maintainers of MuJoCo, MoorPy, SciPy, llama.cpp and the Qwen open-weight releases for providing the open computational infrastructure that enabled deterministic, independently auditable multi-domain verification.

\bmhead{Funding}

No external grant funding was received for this work. Institutional computational and infrastructure support was provided by the State Key Laboratory of Ocean Sensing, Ocean College, the Institute of Fundamental and Transdisciplinary Research, and the Ocean Research Institute at Zhejiang University.

\bmhead{Author contributions}

T.Y. and L.W. conceived the study and designed the executable-schema framework and cross-generation evaluation protocols. T.Y. implemented TENET in OmniForge, executed the multi-domain benchmarks, frozen-archive replays and statistical analyses, and prepared the figures. L.W. supervised the project, guided the theoretical framing and engineering validation, and revised the manuscript. Both authors reviewed and approved the final manuscript.

\bmhead{Competing interests}

The authors declare no competing interests.

\end{document}